\documentclass[11pt]{article}

\usepackage[preprint]{acl}
\usepackage{times}
\usepackage{latexsym}
\usepackage[T1]{fontenc}
\usepackage[utf8]{inputenc}
\usepackage{microtype}
\usepackage{inconsolata}
\usepackage{amsmath}
\usepackage{amssymb}
\usepackage{amsthm}
\usepackage{booktabs}
\usepackage{graphicx}
\usepackage{xcolor}
\usepackage{enumitem}
\usepackage{xspace}
\usepackage{tikz}
\usetikzlibrary{arrows.meta,calc,positioning}
\usepackage{algorithm}
\usepackage{algpseudocode}

\newtheorem{proposition}{Proposition}
\newtheorem{lemma}{Lemma}
\newcommand{\method}{\textup{\textsc{Lease}}\xspace}
\newcommand{\topk}{\operatorname{top}_k}
\newcommand{\ip}[2]{\langle #1,#2\rangle}
\newcommand{\norm}[1]{\lVert #1\rVert}

\title{Lease: Certified Reuse of Sparse Attention Routes for Long-Context Decoding}

\author{
Sanjay Desai$^{1}$,
Aditi Joshi$^{1}$,
Nikhil Bansal$^{2}$,
Kavita Sharma$^{3}$,
Shreya Kulkarni$^{1}$\\
$^{1}$Department of Computer Science and Engineering, Indian Institute of Technology Hyderabad\\
$^{2}$Department of Computer Science and Engineering, National Institute of Technology Karnataka\\
$^{3}$Department of Computer Science, Banaras Hindu University
}

\begin{document}
\maketitle

\begin{abstract}
Chunk-level sparse attention lets each head attend to a few key chunks, but
during decoding the router still scores every chunk at every step.  Routes
change slowly, yet reusing them by query similarity or a fixed interval
silently misses chunks that should enter.  We present \method, which leases
a route with a few slack chunks and keeps it only while it can prove the
route exact.  Because prefix keys are frozen during decoding, a chunk's score
moves by at most the query's drift times its key norm, and an envelope of
these bounds reduces the proof to one comparison per step.  When the test
fails, norm and low-rank screens find every chunk that can still enter, and
rescoring them repairs the route exactly; the same bounds order prefetching
from host memory.  On Llama-3.1-8B at 128K tokens, \method reproduces the
full router's route in every layer, head, and step, and hence its RULER,
NIAH, and LongBench scores, while scoring 4.5\% of the chunks; routing becomes
$9.1\times$ faster and decoding $1.28\times$ faster, against 76.8--94.1\% exact
routes for heuristic reuse.  With the KV cache offloaded, \method decodes
$1.80\times$ faster than per-step routing.
\end{abstract}

\section{Introduction}
\label{sec:intro}

\begin{figure*}[t]
\centering
\resizebox{\textwidth}{!}{
\definecolor{lInk}{HTML}{2B2D42}
\definecolor{lRoute}{HTML}{3D348B}
\definecolor{lCert}{HTML}{5B8E3E}
\definecolor{lFail}{HTML}{D1495B}
\def\fsm{\fontsize{7}{8}\selectfont}
\begin{tikzpicture}[
  >=Latex,
  head/.style={anchor=west, text=lInk, font=\small\bfseries},
  note/.style={text=lInk!80, font=\fsm, align=center},
  okpt/.style={circle, fill=lCert, inner sep=0pt, minimum size=4.2pt},
  badpt/.style={circle, fill=lFail, inner sep=0pt, minimum size=4.6pt},
]
\node[head] at (0,4.55) {(a) Query drift};
\begin{scope}[shift={(2.45cm,2.15cm)}, x=3.4cm, y=3.4cm]
\fill[lCert!8] (0,0) circle (0.35);
\draw[lCert!80!black, line width=0.6pt, dashed] (0,0) circle (0.35);
\draw[lInk!55, line width=0.5pt, densely dotted] (0,0) circle (0.175);
\draw[lInk!35, line width=0.4pt] (0,0) circle (0.52);
\node[okpt, fill=lInk] at (0,0) {};
\node[note, anchor=north, text=lInk] at (0,-0.02) {$q_\tau$};
\coordinate (p1) at (20:0.10);
\coordinate (p2) at (32:0.18);
\coordinate (p3) at (44:0.25);
\coordinate (p4) at (55:0.31);
\coordinate (p5) at (64:0.38);
\coordinate (p6) at (74:0.52);
\draw[lInk!60, line width=0.5pt] (0,0) -- (p1) -- (p2) -- (p3) -- (p4) -- (p5) -- (p6);
\foreach \i in {1,...,5} \node[okpt] at (p\i) {};
\node[badpt] at (p6) {};
\foreach \i in {1,2} \node[note, anchor=west] at ($(p\i)+(0.035,-0.005)$) {\i};
\foreach \i in {3,4,5} \node[note, anchor=east] at ($(p\i)+(-0.03,0)$) {\i};
\node[note, anchor=west, text=lFail!85!black] at ($(p6)+(0.03,0)$) {6: repair};
\node[note, fill=white, inner sep=1pt] at (140:0.175) {$0.175$};
\node[note, fill=lCert!8, inner sep=1pt, text=lCert!70!black] at (-40:0.35) {$0.35$};
\node[note, fill=white, inner sep=1pt] at (-140:0.52) {$0.52$};
\end{scope}
\node[note, anchor=north west, align=left] at (0.05,0.25)
  {radius $r_t=\lVert q_t-q_\tau\rVert$; dashed: certified at\\the anchor; dotted: gap bound of Prop.~\ref{prop:horizon}};

\node[head] at (5.75,4.55) {(b) Certificate};
\begin{scope}[shift={(6.45cm,0.75cm)}]
\begin{scope}[x=9cm, y=1.45cm, shift={(0,-2.6)}]
\draw[->, lInk!60, line width=0.5pt] (0,2.6) -- (0.63,2.6);
\draw[->, lInk!60, line width=0.5pt] (0,2.6) -- (0,4.9);
\node[note, anchor=north] at (0.31,2.36) {drift radius $r$};
\node[note, rotate=90, anchor=south] at (-0.05,3.7) {chunk score};
\foreach \x in {0,0.2,0.4,0.6} {\draw[lInk!60] (\x,2.6) -- (\x,2.56);
  \node[note, anchor=north] at (\x,2.56) {\x};}
\foreach \y in {3,3.5,4,4.5} {\draw[lInk!60] (0,\y) -- (-0.008,\y);
  \node[note, anchor=east] at (-0.008,\y) {\y};}
\draw[lInk!30, line width=0.5pt] (0,3.0) -- (0.6,3.6);
\node[note, text=lInk!55, anchor=west] at (0.6,3.6) {E};
\draw[lInk!30, line width=0.5pt] (0.05,2.6) -- (0.5333,4.5333);
\draw[lInk!30, line width=0.5pt] (0.5333,4.5333) -- (0.6,4.7);
\node[note, text=lInk!55, anchor=west] at (0.6,4.84) {F};
\draw[lFail, line width=1.3pt] (0,3.2) -- (0.5333,4.5333) -- (0.6,4.8);
\node[note, text=lFail!85!black, anchor=west] at (0.6,4.66) {D};
\node[note, text=lFail!85!black] at (0.5,2.88)
  {envelope $U(r)$\\of omitted chunks};
\draw[lCert!80!black, line width=0.6pt, dashed] (0,4.6) -- (0.6,3.7);
\path (0,4.6) -- (0.6,3.7) node[pos=0.9, sloped, above, note, text=lCert!70!black, inner sep=1.5pt] {lease bound};
\draw[lCert!70!black, line width=0.4pt, densely dotted] (0.35,2.6) -- (0.35,4.075);
\node[note, text=lCert!70!black, anchor=south east] at (0.35,2.6) {0.35};
\foreach \r/\t/\u in {0.10/4.55/3.45, 0.18/4.50/3.65, 0.25/4.42/3.825, 0.31/4.30/3.975, 0.38/4.20/4.15}
  {\draw[lCert!60, line width=0.5pt] (\r,\u) -- (\r,\t); \node[okpt] at (\r,\t) {};}
\draw[lFail!60, line width=0.5pt] (0.52,4.05) -- (0.52,4.50);
\node[badpt] at (0.52,4.05) {};
\node[note, anchor=south, text=lCert!70!black] at (0.10,4.58) {$\theta_1$};
\node[note, anchor=south east, text=lCert!70!black] at (0.375,4.2) {$\theta_5$};
\node[note, anchor=west, text=lFail!85!black] at (0.528,4.05) {$\theta_6$};
\draw[lRoute, line width=0.5pt, ->] (0.40,4.78) -- (0.40,4.22);
\node[note, text=lRoute, anchor=south] at (0.40,4.78) {prefetch D ($\rho_D=0.40$)};
\end{scope}
\end{scope}

\node[head] at (12.65,4.55) {(c) Lease membership};
\begin{scope}[shift={(13.35cm,0cm)}]
\def\cw{0.48}\def\ch{0.36}
\def\stR{r}\def\stS{s}\def\stO{o}\def\stP{p}
\foreach \c [count=\ci from 0] in {$\tau$,1,2,3,4,5,6}
  \node[note] at (\ci*\cw+0.24, 4.0) {\c};
\node[note, anchor=east] at (-0.06,4.0) {step};
\foreach \n [count=\ri from 0] in {A,B,C,D,E,F,G,H}
  \node[note] at (-0.2, 3.6-\ri*\ch) {\n};
\foreach \row [count=\ri from 0] in {
  {r,r,r,r,r,r,r}, {r,r,r,r,r,r,s}, {s,s,s,s,s,s,o}, {o,o,o,o,o,p,r},
  {o,o,o,o,o,o,o}, {o,o,o,o,o,o,o}, {o,o,o,o,o,o,o}, {o,o,o,o,o,o,o}} {
  \foreach \st [count=\ci from 0] in \row {
    \pgfmathsetmacro{\xx}{\ci*\cw}\pgfmathsetmacro{\yy}{3.6-\ri*\ch}
    \ifx\st\stR \fill[lRoute] (\xx+0.04,\yy-0.14) rectangle (\xx+\cw-0.04,\yy+0.14);\fi
    \ifx\st\stS \fill[lRoute!25] (\xx+0.04,\yy-0.14) rectangle (\xx+\cw-0.04,\yy+0.14);\fi
    \ifx\st\stO \draw[lInk!25, line width=0.4pt] (\xx+0.04,\yy-0.14) rectangle (\xx+\cw-0.04,\yy+0.14);\fi
    \ifx\st\stP \draw[lRoute, line width=0.9pt] (\xx+0.05,\yy-0.13) rectangle (\xx+\cw-0.05,\yy+0.13);\fi
  }}
\node[note, anchor=east] at (-0.06,0.62) {test};
\foreach \ci in {1,...,5} \node[note, text=lCert!80!black] at (\ci*\cw+0.24,0.62) {$\checkmark$};
\node[note, text=lFail!85!black] at (6*\cw+0.24,0.62) {$\times$};
\node[note, anchor=east] at (-0.06,0.30) {scored};
\foreach \ci/\v in {0/8,1/3,2/3,3/3,4/3,5/3,6/4} \node[note] at (\ci*\cw+0.24,0.30) {\v};
\fill[lRoute] (-0.45,-0.12) rectangle (-0.21,0.04);
\node[note, anchor=west] at (-0.18,-0.04) {route};
\fill[lRoute!25] (0.62,-0.12) rectangle (0.86,0.04);
\node[note, anchor=west] at (0.89,-0.04) {slack};
\draw[lRoute, line width=0.9pt] (1.62,-0.11) rectangle (1.86,0.03);
\node[note, anchor=west] at (1.89,-0.04) {prefetched};
\draw[lInk!25] (-0.45,-0.44) rectangle (-0.21,-0.28);
\node[note, anchor=west] at (-0.18,-0.36) {omitted (KV on CPU)};
\end{scope}
\end{tikzpicture}}
\caption{\method on the toy example of Appendix~\ref{app:example}, with a
route of $k=2$ chunks and one slack chunk.  \textbf{(a)}~At the anchor step
$\tau$, all eight chunks are scored; afterwards the query moves away from
$q_\tau$, and its drift radius $r_t$ grows from $0.10$ to $0.52$ over six
steps.  The dashed disk ($0.35$) is the radius that the anchor scores alone
certify; the dotted disk ($0.175$) is the gap bound of
Proposition~\ref{prop:horizon}.  \textbf{(b)}~Each omitted chunk contributes
a line $s_\tau(j)+r\nu_j$ that bounds its score at drift $r$; their upper
envelope $U$ (red) is compared with the exact lease threshold $\theta_t$, the
second-best score among the leased chunks (dots).  Steps 1--5 pass, step~5
even beyond the dashed disk because $\theta_t$ is computed exactly.  At step~5
the margin is small and chunk~D, whose entry radius is $0.40$, is prefetched.
Step~6 fails: the norm screen admits D and F, a low-rank screen removes F,
and rescoring D alone shows that it enters the route.  \textbf{(c)}~Lease
membership: B moves to the slack position and C leaves the lease; per step
only the three leased chunks are scored, four at the repair.}
\label{fig:overview}
\end{figure*}
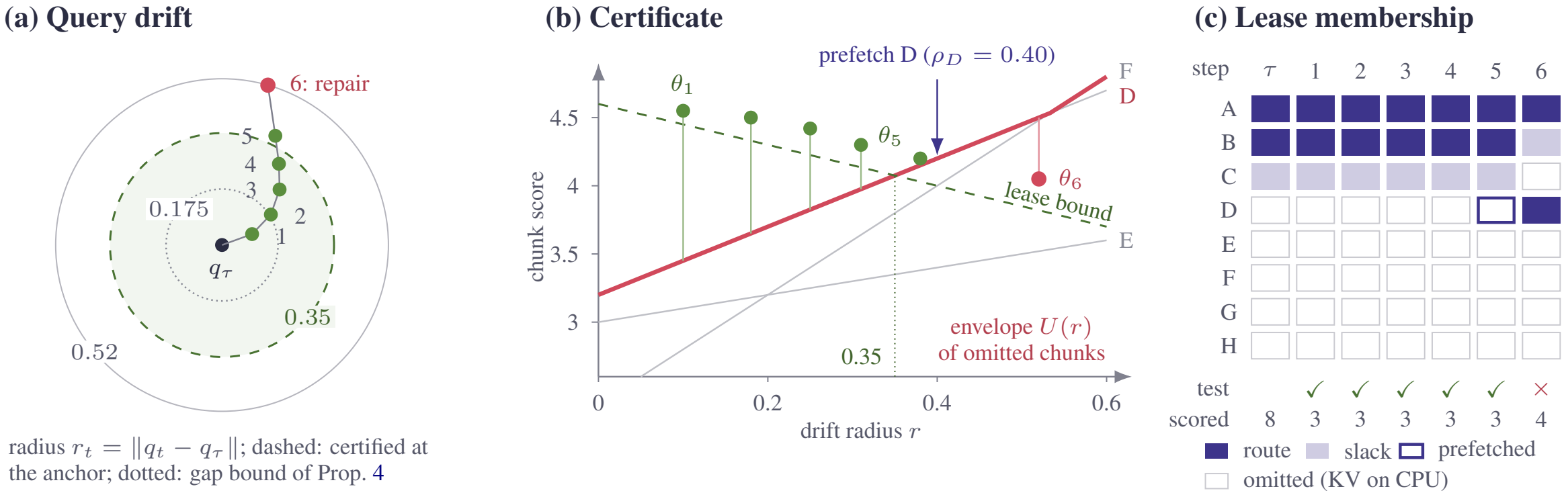

Long-context language models spend most of their decoding time reading the
KV cache.  Dynamic sparse attention reduces this cost by attending, for each
head, to a few key chunks chosen by a router that scores chunk
representations against the current query
\citep{tang2024quest,xiao2024infllm,jiang2024minference}.  DHSA partitions the
prompt into content-aware chunks and routes each query chunk to its
highest-scoring key chunks during prefill, then decodes densely
\citep{xionglong}.  Extending such routing to decoding moves the cost into
the router: at 128K tokens with 64-token chunks, the router of one KV head
reads 2,048 chunk representations per step, as many vectors as the keys of a
32-chunk route.  When the cache is offloaded to host memory, as in
memory-constrained deployments \citep{lee2024infinigen,sun2024shadowkv},
every chunk that enters the route must also cross the PCIe bus.

Routes change slowly from one decoding step to the next, and several systems
reuse selections across steps: by the similarity of consecutive queries
\citep{wu2025tokenselect,yao2026retopk}, by a fixed refresh interval
\citep{xu2024refreshkv}, or by a predictor whose misses are repaired after
the true selection is computed \citep{wang2026prr}; others reuse selections
across layers \citep{yang2024tidaldecode,deshmukh2025kascade,bai2026indexcache}.
None of these can tell, without scoring every chunk again, whether the reused
route is still the router's top-$k$; a chunk that should have entered is
missed silently, and the only remedies are a conservative threshold or a full
rescoring.

\method rests on a property of decoding that prefill lacks: the keys of the
prefix are frozen, and only the query moves.  The change of a chunk's score
since the last full scoring is therefore an inner product of the query's
drift with a fixed vector, bounded by the drift's norm times the chunk's key
norm.  This bound needs no access to the chunk itself, so the classical
top-$k$ stability condition, which normally requires the full score row,
becomes checkable.  \method stores the bound of every omitted chunk as a
line in the drift radius and keeps their upper envelope; a route is
\emph{leased} for as long as the exact score of its $k$-th chunk stays above
the envelope (Figure~\ref{fig:overview}).

On Llama-3.1-8B-Instruct at 128K tokens, \method's routes equal the full
router's in every layer, KV head, and decoding step, so its RULER, NIAH, and
LongBench scores are unchanged, while it scores 92 of 2,048 chunks per step; routing
becomes $9.1\times$ faster and decoding $1.28\times$ faster.  Reuse by refresh
interval or query similarity is slower and keeps only 76.8--94.1\% of routes
exact.  With the KV cache in host memory, \method and prefetching by entry
radius decode $1.80\times$ faster than per-step routing.

Our contributions are:
\begin{itemize}[leftmargin=*,nosep]
  \item \textbf{Certified leases.}  A per-step test of $O(k+e)$ chunk scores
  and one envelope lookup proves that the leased route equals the router's
  top-$k$ over all chunks, with no false acceptances.
  \item \textbf{Slack.}  Leasing $e$ extra chunks widens the certified margin
  to the score gap between ranks $k$ and $k+e+1$, and we bound the
  guaranteed lease length in terms of this gap and the drift rate.
  \item \textbf{Exact repair.}  When the test fails, a norm screen over
  scalars and a low-rank screen on its survivors, each provably never looser
  than the last, find every chunk that can still enter; rescoring those
  chunks repairs the route exactly without a full rescoring.
  \item \textbf{Offloaded decoding.}  With the cache in host memory, the
  lease is the set of resident chunks, route changes inside it are free, and
  the entry radius of each omitted chunk orders prefetching before the
  certificate fails.
\end{itemize}

\section{Preliminaries}
\label{sec:prelim}

\paragraph{Chunk routing in decoding.}
Fix a layer and a KV head with query heads $\mathcal G$.  The prefix at step
$t$ is partitioned into chunks $1,\dots,N_t$, and chunk $j$ has a
representation $\kappa_j\in\mathbb R^d$, such as DHSA's length-normalized
pooled key \citep{xionglong}, with the softmax scale absorbed.  Once a chunk is
complete, its representation does not change.  The router scores chunk $j$
against the step-$t$ queries $q_{t,h}$ by
\begin{equation}
  s_t(j)=\max_{h\in\mathcal G}\ip{q_{t,h}}{\kappa_j},
  \label{eq:score}
\end{equation}
so that one route serves all query heads that share the KV head; the mean
over heads, or a single head, satisfies every bound below as well.  A
mandatory set $M_t$, the sink chunk and a local window that contains the
chunk being written, is always attended.  The route is
\begin{equation}
  R_t=\topk\{s_t(j):\ j\le N_t,\ j\notin M_t\},
  \label{eq:route}
\end{equation}
with ties broken by chunk index, and attention is computed exactly over the
tokens of $R_t\cup M_t$.

\paragraph{Cost of per-step routing.}
Scoring all chunks costs $N_t|\mathcal G|d$ multiply-adds and reads all $N_t$
representations at every step, layer, and KV head.  The attention itself
reads the keys and values of $k$ chunks of $c$ tokens each, so routing is a
large share of decoding traffic whenever $N_t$ is comparable to $kc$, which
is the regime of long prompts and short routes.

\paragraph{Offloaded caches.}
When the token-level KV cache resides in host memory, the GPU holds the
chunk representations, the mandatory chunks, and a cache of routed chunks.  A
chunk that enters the route and is not resident must be fetched before
attention can proceed, so route stability determines transfer volume as
well as routing cost.

\section{\method}
\label{sec:method}

\subsection{Leases and the Drift Bound}
\label{sec:lease}

At an \emph{anchor} step $\tau$, \method scores every chunk, stores the
anchor queries $q_{\tau,h}$, the anchor scores $s_\tau(j)$ and per-head scores
$s_{\tau,h}(j)=\ip{q_{\tau,h}}{\kappa_j}$, and the norms $\nu_j=\norm{\kappa_j}$.
It leases the $k+e$ highest-scoring chunks,
\begin{equation}
  L=\operatorname{top}_{k+e}\{s_\tau(j)\},
\end{equation}
where the route takes $k$ of them and the other $e$ are \emph{slack}.  The
remaining anchor-time chunks form the omitted set $\Omega$.  Chunks that
become routable after $\tau$, because they are completed or leave the local
window, form the fresh set $F_t$; they have no anchor score and are scored
exactly at every step until the next anchor.

At a later step $t$, the drift of the queries is
\begin{equation}
  r_t=\max_{h\in\mathcal G}\norm{q_{t,h}-q_{\tau,h}}.
\end{equation}

\begin{lemma}[Drift bound]
\label{lem:drift}
For every chunk $j$ that existed at $\tau$,
$|s_t(j)-s_\tau(j)|\le r_t\,\nu_j$.
\end{lemma}

\noindent\textit{Proof.}
A maximum of functions differs from another maximum by at most the largest
difference of their terms, so
$|s_t(j)-s_\tau(j)|\le\max_h|\ip{q_{t,h}-q_{\tau,h}}{\kappa_j}|\le r_t\nu_j$
by the Cauchy--Schwarz inequality.  The key $\kappa_j$ is the same at both
steps because the chunk is complete. \hfill$\square$

\subsection{The Envelope Test}
\label{sec:envelope}

Lemma~\ref{lem:drift} bounds each omitted chunk's current score by a line in
the drift radius, $s_\tau(j)+r\nu_j$.  \method stores their upper envelope
\begin{equation}
  U(r)=\max_{j\in\Omega}\bigl(s_\tau(j)+r\,\nu_j\bigr),
  \label{eq:envelope}
\end{equation}
a convex, nondecreasing, piecewise-linear function built once per anchor.  At
step $t$, \method scores the candidates $A_t=L\cup F_t$ exactly, takes their
$k$-th largest score $\theta_t$, and accepts the route $\topk(A_t)$ if
\begin{equation}
  U(r_t)<\theta_t.
  \label{eq:test}
\end{equation}
The test costs $|A_t|$ chunk scores, the drift of $|\mathcal G|$ queries, and
a binary search over the envelope's breakpoints.  Two properties make it
tighter than a fixed radius computed at the anchor.  The threshold
$\theta_t$ is exact rather than a lower bound, so the lease survives as long
as the leased chunks keep their scores, even if the query has moved far.  And
the envelope uses each chunk's own norm, so a high-norm chunk far below the
cutoff and a low-norm chunk just below it are both bounded tightly.

\subsection{Slack}
\label{sec:slack}

Without slack, the route itself is the lease and the test compares the
weakest route chunk with the strongest omitted one, which is usually close.
Leasing $e$ more chunks moves the strongest omitted chunk down to rank
$k+e+1$; the route can still change inside the lease without any test
failing, because $\theta_t$ is recomputed exactly among all leased chunks.
Slack therefore trades $e$ extra chunk scores per step, and $e$ extra
resident chunks when the cache is offloaded, for longer leases
(Proposition~\ref{prop:horizon}).

\subsection{Exact Repair}
\label{sec:repair}

When the test fails, some omitted chunk may enter, but most cannot.  \method
narrows the omitted set in two screens before scoring anything.

\paragraph{Norm screen.}
The candidates whose line reaches the threshold,
\begin{equation}
  C^{(1)}_t=\{j\in\Omega:\ s_\tau(j)+r_t\nu_j\ge\theta_t\},
\end{equation}
are found with two scalars per chunk, a factor of $d$ fewer operations than
scoring.

\paragraph{Low-rank screen.}
Let $P\in\mathbb R^{d\times p}$ be an orthonormal basis of the leading
principal directions of the chunk representations, computed once from the
prefix.  Write $\delta_h=q_{t,h}-q_{\tau,h}$, and let $x^\perp=(I-PP^\top)x$.
Splitting each inner product into the subspace and its complement gives
\begin{equation}
\begin{aligned}
  u_t(j)=\max_{h\in\mathcal G}\Bigl(&s_{\tau,h}(j)+\ip{P^\top\delta_h}{P^\top\kappa_j}\\
  &+\norm{\delta_h^\perp}\norm{\kappa_j^\perp}\Bigr),
\end{aligned}
  \label{eq:lowrank}
\end{equation}
which needs the stored projections $P^\top\kappa_j$ and residual norms
$\norm{\kappa_j^\perp}$, costs $|\mathcal G|p$ operations per chunk, and is
evaluated only on $C^{(1)}_t$.  The survivors are
$C^{(2)}_t=\{j\in C^{(1)}_t:\ u_t(j)\ge\theta_t\}$.

\paragraph{Rescoring and lease update.}
\method rescores the survivors in decreasing order of their bounds $u_t(j)$,
raising $\theta_t$ to the $k$-th best exact score among $A_t$ and the chunks
rescored so far, and stops at the first survivor whose bound is below the
current threshold.  With $S_t$ the rescored chunks, it returns
$\topk(A_t\cup S_t)$.  The lease is updated in place: the $k+e$ best of
$L\cup S_t$ by their current scores become the new lease, chunks that leave it rejoin $\Omega$ with
their anchor lines, and the envelope is rebuilt from the stored lines.  The
anchor, and with it every bound, stays valid, because
Lemma~\ref{lem:drift} refers only to anchor scores.

\paragraph{Re-anchoring.}
The screens lose selectivity as the drift grows.  \method re-anchors, scoring
every chunk with the current queries, when the norm screen admits more than
a fraction $\phi$ of $\Omega$ or when the fresh set exceeds $f_{\max}$
chunks; re-anchoring resets the drift to zero and merges fresh chunks into
the anchor.

\begin{algorithm}[t]
\caption{One decoding step of \method for a layer and KV head.}
\label{alg:step}
\small
\begin{algorithmic}[1]
\State $r_t\gets\max_h\norm{q_{t,h}-q_{\tau,h}}$
\State score $A_t=L\cup F_t$ exactly; $\theta_t\gets$ $k$-th largest score
\If{$U(r_t)<\theta_t$}
  \State $R_t\gets\topk(A_t)$ \Comment{certified, no repair}
  \If{$\rho^*(\theta_t)-r_t<\lambda$} prefetch by entry radius \EndIf
\Else
  \State $C^{(1)}\gets\{j\in\Omega: s_\tau(j)+r_t\nu_j\ge\theta_t\}$
  \If{$|C^{(1)}|>\phi|\Omega|$} re-anchor; \Return full route \EndIf
  \State $C^{(2)}\gets\{j\in C^{(1)}: u_t(j)\ge\theta_t\}$ \Comment{Eq.~\ref{eq:lowrank}}
  \State rescore $C^{(2)}$ by decreasing $u_t$ until $u_t<\theta_t$; call them $S$
  \State $R_t\gets\topk(A_t\cup S)$; fetch entering chunks not resident
  \State update $L$, $\Omega$, and $U$
\EndIf
\State attend exactly over the tokens of $R_t\cup M_t$
\end{algorithmic}
\end{algorithm}

\subsection{Offloaded Decoding and Prefetching}
\label{sec:offload}

With an offloaded cache, \method keeps the token KV of the leased chunks
resident on the GPU along with the chunk representations, the mandatory
chunks, and the fresh chunks, which are recent and already resident.  While
the lease holds, no transfer occurs, even if the route moves between leased
chunks.  To hide the latency of the transfers a repair needs, \method uses the
\emph{entry radius}
\begin{equation}
  \rho_j(\theta)=\frac{\theta-s_\tau(j)}{\nu_j},
  \label{eq:entry}
\end{equation}
the drift at which chunk $j$'s bound reaches threshold $\theta$.  The smallest
entry radius, $\rho^*(\theta)$, is the drift at which the test would fail if
$\theta$ stayed fixed, and the chunk that attains it lies on the envelope
(Proposition~\ref{prop:envelope}).  When the remaining margin
$\rho^*(\theta_t)-r_t$ falls below a lookahead $\lambda$, \method computes the
entry radii of the omitted chunks and prefetches those within
$r_t+\lambda$ in increasing order, up to a transfer budget; a prefetched chunk
that never enters is evicted first.  Algorithm~\ref{alg:step} summarizes a
step.

\section{Analysis}
\label{sec:analysis}

\begin{table*}[t]
\centering
\small
\setlength{\tabcolsep}{7pt}
\begin{tabular}{@{}lcccccc@{}}
\toprule
Method & Exact cells (\%) & Top-$k$ recall (\%) & Scored chunks & RULER & NIAH & Tokens/s \\
\midrule
Full router & 100.0 & 100.0 & 2048 & 78.6 & 97.4 & 20.1 \\
\midrule
Refresh every 8 & 76.8 & 98.9 & 256 & 77.5 & 94.8 & 24.8 \\
Query-similarity reuse & 89.4 & 99.6 & 310 & 78.0 & 96.1 & 24.2 \\
ReTopK-style reuse & 94.1 & 99.8 & 226 & 78.3 & 96.7 & 23.9 \\
\method & \textbf{100.0} & \textbf{100.0} & \textbf{92} & \textbf{78.6} & \textbf{97.4} & \textbf{25.8} \\
\bottomrule
\end{tabular}
\caption{Decoding at 128K tokens with Llama-3.1-8B-Instruct, with RULER and
NIAH at 128K tokens.  Exact cells is
the share of (layer, KV head, step) cells whose route equals the full
router's; top-$k$ recall is the share of the full route that is selected;
scored chunks is the mean number of chunks scored exactly per cell, out of
2,048.  Bold marks the best reuse method in each column.}
\label{tab:main}
\end{table*}

\paragraph{Exactness.}
The first result states that a passing test never accepts a wrong route.

\begin{proposition}[Certified lease]
\label{prop:exact}
If $U(r_t)<\theta_t$, then $\topk(A_t)=R_t$.
\end{proposition}

\noindent\textit{Proof.}
Every routable chunk at step $t$ lies in $A_t$ or in $\Omega$.  For
$j\in\Omega$, Lemma~\ref{lem:drift} and Equation~\ref{eq:envelope} give
$s_t(j)\le s_\tau(j)+r_t\nu_j\le U(r_t)<\theta_t$.  At least $k$ chunks of $A_t$
score $\theta_t$ or more, so no omitted chunk belongs to the top-$k$ over all
routable chunks, which therefore equals the top-$k$ over $A_t$.  The strict
inequality makes ties with omitted chunks impossible.\hfill$\square$

\paragraph{Envelope and prefetch order.}
The envelope can be built and queried cheaply, and its structure explains
why the entry radius is the right prefetch order.

\begin{proposition}[Envelope]
\label{prop:envelope}
$U$ is convex, nondecreasing, and piecewise linear on $r\ge0$, and it can be
built in $O(|\Omega|\log|\Omega|)$ time and evaluated in $O(\log|\Omega|)$.
For $\theta>U(0)$, $U(r)<\theta$ holds exactly when
$r<\rho^*(\theta)=\min_{j\in\Omega}\rho_j(\theta)$, and a chunk attaining
$\rho^*(\theta)$ attains $U$ at $r=\rho^*(\theta)$.
\end{proposition}

\noindent\textit{Proof.}
$U$ is a maximum of lines with nonnegative slopes, which gives the first
claim, and the upper envelope of lines sorted by slope is found by one
monotone scan, after which evaluation is a binary search over breakpoints.
A chunk with $\nu_j=0$ has a constant line below $\theta$ and never enters;
set its entry radius to infinity.  For $\nu_j>0$, line $j$ is below $\theta$
exactly when $r<\rho_j(\theta)$, and $U(r)<\theta$ exactly when every line is,
that is, when $r<\rho^*(\theta)$.  At $r=\rho^*$, the minimizing line equals
$\theta$ and every other line is at most $\theta$, so the minimizer attains
the envelope there.\hfill$\square$

\noindent
Under a fixed threshold, chunks therefore become possible entrants in the
order of their entry radii, and the first of them is on the envelope; this is
the order in which \method prefetches.

\paragraph{Safety of the screens.}
The repair must not drop a chunk that enters, and its second screen should
help rather than hurt.

\begin{proposition}[Exact repair]
\label{prop:repair}
For every $j\in\Omega$, $s_t(j)\le u_t(j)\le s_\tau(j)+r_t\nu_j$.  Hence
$C^{(2)}_t\subseteq C^{(1)}_t$, and the bound-ordered rescoring returns
$\topk(A_t\cup S_t)=R_t$.
\end{proposition}

\noindent\textit{Proof.}
For each head, $\ip{\delta_h}{\kappa_j}=\ip{P^\top\delta_h}{P^\top\kappa_j}+
\ip{\delta_h^\perp}{\kappa_j^\perp}$, and the second term is at most
$\norm{\delta_h^\perp}\norm{\kappa_j^\perp}$; taking the maximum of
$s_{\tau,h}(j)+\ip{\delta_h}{\kappa_j}$ over heads gives $s_t(j)\le u_t(j)$.
For the upper inequality, the Cauchy--Schwarz inequality in the subspace and
then in $\mathbb R^2$ gives
$\ip{P^\top\delta_h}{P^\top\kappa_j}+\norm{\delta_h^\perp}\norm{\kappa_j^\perp}
\le\norm{\delta_h}\nu_j\le r_t\nu_j$, and the maximum over heads of
$s_{\tau,h}(j)$ plus this term is at most $s_\tau(j)+r_t\nu_j$.  A chunk outside
$C^{(2)}_t$ thus scores below $\theta_t$.  When the rescoring stops, every
survivor not yet rescored has $s_t(j)\le u_t(j)$ below the current threshold,
the $k$-th largest score in $A_t\cup S_t$, and the threshold only rises as
chunks are rescored.  No chunk outside $A_t\cup S_t$ can therefore enter, and
the argument of Proposition~\ref{prop:exact} completes the proof.\hfill$\square$

\noindent
The same argument covers several repairs in a row: after an in-place lease
update, every omitted chunk still carries its anchor line, and
Lemma~\ref{lem:drift} still holds.  \method's routes are therefore identical
to those of scoring every chunk at every step, and its attention outputs
differ from that router's only by floating-point reordering.

\paragraph{Slack and lease length.}
Let $s_\tau^{(1)}\ge s_\tau^{(2)}\ge\cdots$ be the sorted anchor scores of the
routable chunks, let $g_e=s_\tau^{(k)}-s_\tau^{(k+e+1)}$ be the gap that slack
$e$ opens, and let $\nu_{\max}=\max_j\nu_j$.

\begin{proposition}[Guaranteed lease]
\label{prop:horizon}
If no repair has occurred since $\tau$ and $2r_t\nu_{\max}<g_e$, the test
passes at step $t$.  The gap $g_e$ is nondecreasing in $e$, and if the drift
grows at most linearly, $r_t\le v\,(t-\tau)$, the test passes at every step
with $t-\tau<g_e/(2v\nu_{\max})$.
\end{proposition}

\noindent\textit{Proof.}
The $k$ best leased chunks have anchor scores at least $s_\tau^{(k)}$, and by
Lemma~\ref{lem:drift} their current scores are at least
$s_\tau^{(k)}-r_t\nu_{\max}$, so $\theta_t\ge s_\tau^{(k)}-r_t\nu_{\max}$; fresh
chunks can only raise $\theta_t$.  Every omitted chunk has anchor score at most
$s_\tau^{(k+e+1)}$, so $U(r_t)\le s_\tau^{(k+e+1)}+r_t\nu_{\max}$.  The test passes
when the first bound exceeds the second.  Monotonicity of $g_e$ follows from
the sorting, and the last claim from substituting the drift
bound.\hfill$\square$

\noindent
Proposition~\ref{prop:horizon} is conservative, since the test uses exact
thresholds and per-chunk norms; in Figure~\ref{fig:overview}, it guarantees
a drift of $0.175$ while the lease lasts until $0.52$.  Its role is to
explain how slack pays: each extra leased chunk costs one chunk score per
step, and it lengthens the guaranteed lease by the score gap it adds.
Appendix~\ref{app:cost} turns this into a cost model for choosing $e$.

\section{Experiments}
\label{sec:experiments}

\subsection{Setup}
\label{sec:setup}

We decode with Llama-3.1-8B-Instruct in BF16 on one A100-80GB GPU at batch
size 1, generating 256 tokens per request with greedy decoding.  Routing uses
DHSA's chunk representations \citep{xionglong} with 64-token chunks and a
route of $k=32$ chunks per KV head, and the full router and \method use the
same representations, so any difference between their routes comes from
reuse.  \method uses $e=16$ slack chunks, a low-rank screen with $p=16$, and
re-anchors when the norm screen admits more than $\phi=0.25$ of the omitted
chunks or when more than $f_{\max}=2$ chunks are fresh.  At 128K tokens we report RULER \citep{hsieh2024ruler} and
needle-in-a-haystack retrieval (NIAH; \citealp{kamradt2023needle}), and we
report LongBench \citep{bai2024longbench} separately at its native context
lengths.  We compare the route of every cell, a triple of layer, KV head, and decoding
step, with the full router's.  Scored chunks counts every chunk scored
exactly in a cell, including those of repairs and re-anchors; router
speedup is the ratio of the full router's routing time to \method's,
including tests, screens, repairs, and re-anchors.

The baselines reuse routes with the same router.  \emph{Full router} scores
every chunk at every step and is the reference.  \emph{Refresh every 8}
routes in full every eighth step and reuses the route in between, the
schedule of interval-based refreshing \citep{xu2024refreshkv}.
\emph{Query-similarity reuse}, after TokenSelect \citep{wu2025tokenselect},
keeps the previous route of a layer and KV head when the mean cosine
similarity of consecutive queries over the head group,
$\frac{1}{|\mathcal G|}\sum_{h\in\mathcal G}\cos(q_{t,h},q_{t-1,h})$, is at
least 0.95, and routes in full otherwise, with no forced refresh.
\emph{ReTopK-style reuse} reranks the supports of similar cached queries
exactly and falls back to full routing when reuse looks unreliable
\citep{yao2026retopk}.

\subsection{Main Results}
\label{sec:main}

\method is the only reuse method that keeps every route exact
(Table~\ref{tab:main}).  Its routes match the full router's in all cells, so
its RULER and NIAH scores at 128K tokens are identical to the full router's,
78.6 and 97.4, while it scores 92 chunks per cell instead of 2,048, 95.5\% fewer.  This
makes routing $9.1\times$ faster and decoding $1.28\times$ faster, 25.8 against
20.1 tokens per second.  The routing speedup is smaller than the reduction in
scored chunks because the drift, the envelope lookup, and the screens add
work that the full router does not do.

The heuristic baselines are also faster than the full router but give up
exactness.  Refreshing every eighth step scores 256 chunks per cell and
reaches 24.8 tokens per second, but only 76.8\% of its cells are exact, and it
loses 1.1 points on RULER and 2.6 on NIAH.  Query-similarity reuse and
ReTopK-style reuse keep 89.4\% and 94.1\% of cells exact and lose 0.6 and 0.3
points on RULER and 1.3 and 0.7 on NIAH.  Their top-$k$ recall stays at or
above 98.9\%, so the missed chunks are few, but they still lower task scores,
most of all on needle retrieval, which is consistent with retrieval depending
on single chunks that enter the route late.  \method scores fewer chunks than
all three and is faster than all of them.

\begin{table}[t]
\centering
\small
\begin{tabular}{@{}lc@{}}
\toprule
Method & LongBench \\
\midrule
Full router & 48.2 \\
\midrule
Refresh every 8 & 47.7 \\
Query-similarity reuse & 47.9 \\
ReTopK-style reuse & 48.0 \\
\method & \textbf{48.2} \\
\bottomrule
\end{tabular}
\caption{LongBench at its native context lengths.}
\label{tab:longbench}
\end{table}

The same holds at LongBench's native lengths (Table~\ref{tab:longbench}):
\method matches the full router's 48.2, while the heuristics lose 0.2 to 0.5
points.

\begin{figure}[t]
\centering
\includegraphics[width=\columnwidth]{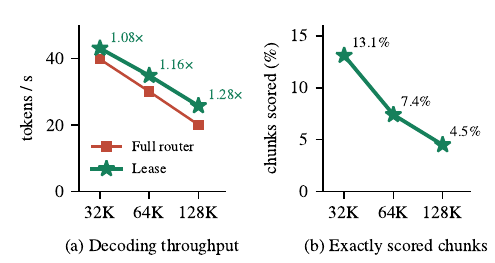}
\caption{Decoding throughput of the full router and \method, and the share of
chunks \method scores exactly, at 32K, 64K, and 128K tokens (512, 1,024, and
2,048 chunks); labels in (a) give \method's speedup.}
\label{fig:context}
\end{figure}

Figure~\ref{fig:context} varies the context length.  The share of chunks that
\method scores exactly falls from 13.1\% at 32K tokens to 7.4\% at 64K and 4.5\%
at 128K: the chunks scored per cell grow only from about 67 to 92 while the
number of chunks quadruples, because the lease and the repairs do not grow
with the context and only re-anchors do.  The decoding speedup grows accordingly, from
$1.08\times$ at 32K to $1.16\times$ at 64K and $1.28\times$ at 128K.  The
end-to-end gain is smaller than the routing gain because \method leaves the
model's weight reads and the sparse attention unchanged, and these dominate
decoding at short contexts.

\subsection{Lease Lifetime and Query Drift}
\label{sec:lifetime}

\begin{table}[t]
\centering
\small
\begin{tabular}{@{}lr@{}}
\toprule
Steps, at 128K tokens & Value \\
\midrule
Certified by the test & 87.2\% \\
Repaired exactly & 10.6\% \\
Re-anchored & 2.2\% \\
Mean interval between re-anchors & 45.5 \\
Median run of certified steps & 6 \\
Route overlap of consecutive steps & 96.9\% \\
Certified steps whose route changed & 16.7\% \\
\midrule
\multicolumn{2}{@{}l}{\emph{Candidates on failed steps}} \\
Omitted chunks & 2000 \\
\quad after the norm screen & 274 \\
\quad after the low-rank screen & 29 \\
\quad rescored exactly & 6.7 \\
\bottomrule
\end{tabular}
\caption{Lease lifetime with $e=16$: outcomes of decoding steps, measured per
cell, and the mean number of candidates at each stage of a repair.}
\label{tab:lifetime}
\end{table}

Table~\ref{tab:lifetime} shows how leases evolve.  The test certifies 87.2\%
of steps, 10.6\% are repaired, and 2.2\% re-anchor, once every 45.5 steps on
average.  Certified runs are short, with a median of six steps, so most
leases continue through repairs rather than ending: a repair keeps the
anchor and its bounds and only swaps lease members.  Routes are not static
during a lease: consecutive steps share 96.9\% of their route chunks, and the
route changes in 16.7\% of certified steps.  These changes happen inside the
lease, where the exact threshold covers them, so \method does more than
reuse unchanged routes.

\begin{table}[t]
\centering
\small
\setlength{\tabcolsep}{3pt}
\begin{tabular}{@{}lccc@{}}
\toprule
Method & Sync.\ fetch & PCIe (MB/s) & Tok/s \\
\midrule
Full router, on demand & 0.42 & 37.5 & 10.9 \\
\method, no prefetch & 0.14 & \textbf{18.8} & 16.8 \\
\method + prefetch & \textbf{0.03} & 28.6 & \textbf{19.6} \\
\midrule
All KV on the GPU & 0 & 0 & 25.8 \\
\bottomrule
\end{tabular}
\caption{Decoding at 128K tokens with the token KV cache in host memory:
synchronous chunk fetches per step, layer, and KV head, total PCIe traffic,
and throughput.  The last
row keeps the whole cache on the GPU and runs \method.}
\label{tab:offload}
\end{table}

The screens make repairs cheap.  Of the 2,000 omitted chunks, the norm screen
keeps 274 on average, the low-rank screen 29, and the bound-ordered
rescoring stops after 6.7, so a repair scores a few chunks where a full
rescoring would score 2,048.  Re-anchors now account for about half of the
remaining work: $0.022\times2{,}048\approx45$ of the 92 chunks scored per cell
come from re-anchoring steps (Appendix~\ref{app:cost}).

\subsection{Offloaded Decoding}
\label{sec:offload-results}

With the cache in host memory (Table~\ref{tab:offload}), the full router
fetches every entering chunk on demand and decodes 10.9 tokens per second.
\method without prefetching cuts synchronous fetches from 0.42 to 0.14 per step
and PCIe traffic from 37.5 to 18.8~MB/s, because route changes inside the
lease need no transfer, and reaches 16.8 tokens per second.  Prefetching by
entry radius lowers synchronous fetches to 0.03 and raises throughput to 19.6
tokens per second, $1.80\times$ the full router, although it moves more data,
28.6~MB/s: 72.4\% of the staged chunks enter the route before eviction, and
the rest are wasted transfers.  The traffic is far below the PCIe bandwidth in
every configuration, so throughput is limited by the latency of synchronous
fetches rather than by their volume, which is why trading traffic for fewer
stalls pays.  Of the 0.14 synchronous fetches without prefetching, 0.124
bring in chunks that enter at ordinary repairs and 0.016 come from fresh
chunks and re-anchors.  The prefetcher stages 90.1\% of the former in advance,
which leaves $0.124\cdot(1-0.901)+0.016\approx0.03$, the measured rate.
Offloaded \method reaches 76\% of the throughput of keeping the whole cache on
the GPU.

\subsection{Ablations}
\label{sec:ablation}

\begin{table}[t]
\centering
\small
\setlength{\tabcolsep}{3.5pt}
\begin{tabular}{@{}rccccc@{}}
\toprule
$e$ & Pass & Re-anchor & Router & Tokens/s & Slack KV \\
\midrule
0 & 56.2\% & 18.1\% & $3.2\times$ & 22.4 & 0 \\
4 & 75.4\% & 5.8\% & $6.9\times$ & 24.3 & 32\,MB \\
8 & 83.9\% & 3.1\% & $8.4\times$ & 25.2 & 64\,MB \\
16 & 87.2\% & 2.2\% & $\mathbf{9.1\times}$ & \textbf{25.8} & 128\,MB \\
32 & \textbf{89.6\%} & \textbf{1.8\%} & $8.8\times$ & 25.6 & 256\,MB \\
\bottomrule
\end{tabular}
\caption{Slack at 128K tokens: share of steps certified and re-anchored,
router speedup, throughput, and the extra GPU memory for slack chunks.}
\label{tab:slack}
\end{table}

\begin{table}[t]
\centering
\small
\begin{tabular}{@{}lccc@{}}
\toprule
Low-rank screen & Rescored & Router & Metadata \\
\midrule
None & 41.8 & $7.8\times$ & 19\,MB \\
$p=8$ & 12.6 & $8.8\times$ & 32\,MB \\
$p=16$ & 6.7 & $\mathbf{9.1\times}$ & 48\,MB \\
$p=32$ & \textbf{3.9} & $8.7\times$ & 81\,MB \\
\bottomrule
\end{tabular}
\caption{Rank of the low-rank screen: chunks rescored exactly per repair,
router speedup, and certificate metadata per request.}
\label{tab:lowrank}
\end{table}

\paragraph{Slack.}
Slack is what makes leases last (Table~\ref{tab:slack}).  Without it, the
test passes on 56.2\% of steps, 18.1\% re-anchor, and routing is only
$3.2\times$ faster.  Four slack chunks raise the pass rate to 75.4\% and cut
re-anchoring to 5.8\%, and sixteen reach 87.2\% and 2.2\%, with the best router
speedup and throughput.  Doubling to 32 still lengthens leases, to 89.6\%
certified and 1.8\% re-anchored, but lowers the router speedup to $8.8\times$
and throughput to 25.6 tokens per second, because every step scores the extra
chunks; it also doubles the slack memory to 256~MB.  This is the trade-off of
Appendix~\ref{app:cost}: slack pays while the gap it adds outweighs the
chunks it costs.

\paragraph{Low-rank screen.}
Without the low-rank screen, a repair rescores 41.8 chunks and routing is
$7.8\times$ faster (Table~\ref{tab:lowrank}).  A rank of 8 cuts the rescored
chunks to 12.6 and a rank of 16 to 6.7, at $9.1\times$.  A rank of 32 rescores
only 3.9 chunks but is slower, $8.7\times$, because projecting the drift and
evaluating Equation~\ref{eq:lowrank} cost more than the rescoring they save,
and it needs 81~MB of metadata against 48~MB.

\paragraph{Components.}
Every variant of \method in Table~\ref{tab:ablation} stays exact, as
Propositions~\ref{prop:exact} and~\ref{prop:repair} guarantee, so the
ablations differ only in speed.  Removing slack costs the most, 3.4 tokens per
second.  A single norm for all chunks instead of per-chunk norms loosens the
envelope and costs 2.9; re-anchoring on every failed test instead of
repairing costs 2.7; and replacing the exact threshold $\theta_t$ by its
lower bound at the anchor costs 2.4.  Dropping the low-rank screen costs 1.7.
The query-similarity heuristic is faster than all five ablated variants but
slower than \method, and it keeps only 89.4\% of cells exact.

\paragraph{Overheads.}
The certificate metadata takes about 48~MB per request and the slack chunks
about 128~MB of GPU memory at 128K tokens.  Computing the low-rank bases and
building the envelopes takes 25 to 35~ms per request at 128K tokens.  Since
\method saves $1/20.1-1/25.8\approx11$~ms per token, this cost is recovered
after 2.3 to 3.2 tokens; over a 256-token generation, which saves about
2.8~s, it is about 1\% of the saving.

\begin{table}[t]
\centering
\small
\begin{tabular}{@{}lcc@{}}
\toprule
Configuration & Exact cells & Tokens/s \\
\midrule
\method & 100.0 & \textbf{25.8} \\
$-$ slack & 100.0 & 22.4 \\
$-$ low-rank screen & 100.0 & 24.1 \\
Re-anchor on every failure & 100.0 & 23.1 \\
One global norm, not per chunk & 100.0 & 22.9 \\
Anchor lower bound, not exact $\theta_t$ & 100.0 & 23.4 \\
\midrule
Query-similarity heuristic & 89.4 & 24.2 \\
\bottomrule
\end{tabular}
\caption{Components of \method at 128K tokens: share of exact cells (\%) and
throughput.}
\label{tab:ablation}
\end{table}

\section{Related Work}
\label{sec:related}

\paragraph{Sparse attention for decoding.}
Quest bounds the score of each KV page by channel-wise minima and maxima and
attends to the top pages at every step \citep{tang2024quest}, InfLLM
retrieves blocks from a context memory \citep{xiao2024infllm}, MagicPIG
samples keys with locality-sensitive hashing \citep{chen2025magicpig}, and
Loki ranks keys in a low-dimensional subspace \citep{singhania2024loki}.
InfiniGen and ShadowKV keep part of the cache in host memory and fetch the
keys a step needs \citep{lee2024infinigen,sun2024shadowkv}.  DHSA routes
query chunks to content-aware key chunks during prefill and decodes densely
\citep{xionglong}.  These methods choose what to attend to at every step;
\method extends DHSA's chunk routing to decoding and decides when the choice
need not be recomputed.

\paragraph{Reusing selections.}
TokenSelect reuses a selection when consecutive queries are similar
\citep{wu2025tokenselect}, ReTopK reuses supports of similar past queries
and falls back to a full selection when reuse looks unreliable
\citep{yao2026retopk}, RefreshKV alternates full attention with attention
over a subset refreshed at full steps \citep{xu2024refreshkv}, and PRR
predicts blocks from temporal locality and folds in missed blocks once the
true selection is known \citep{wang2026prr}.  Across layers, TidalDecode,
Kascade, and IndexCache compute selections at a few layers and reuse them in
the others
\citep{yang2024tidaldecode,deshmukh2025kascade,bai2026indexcache}.  These
methods decide reuse by similarity, schedule, or prediction; \method proves
that a reused route is the router's top-$k$ without computing it, and
repairs it exactly when it is not.

\paragraph{Certificates and bounded search.}
Kinetic data structures maintain a geometric structure over moving points by
certificates that are rechecked only when they can fail
\citep{basch1999kinetic}, and branch-and-bound search for maximum inner
products prunes candidates with norm bounds over trees
\citep{ram2012conetree}.  \method applies the first idea to sparse attention
routes, where only the query moves, and uses norm bounds over the change of
the query rather than over the keys, so that a single envelope covers every
omitted chunk.

\section{Conclusion}
\label{sec:conclusion}

\method reuses sparse attention routes during decoding only while it can
prove them exact.  Because prefix keys are frozen, the drift of the query
bounds every chunk's change of score, and an envelope of these bounds turns
the top-$k$ stability condition into one comparison per step.  Slack chunks
lengthen leases by the score gap they add, a cascade of norm and low-rank
screens repairs failed leases without full rescoring, and entry radii order
prefetching when the cache lives in host memory.  On Llama-3.1-8B-Instruct at 128K
tokens, \method returns the full router's route in every cell while scoring
4.5\% of the chunks, which speeds up routing by $9.1\times$ and decoding by
$1.28\times$, and with an offloaded cache it decodes $1.80\times$ faster than
per-step routing.  Its savings come without approximating the router.

\section*{Limitations}

\method certifies the router's top-$k$, not the attention mass it captures,
so it inherits the router's accuracy relative to dense attention.  Its
end-to-end gain grows with context length, from $1.08\times$ at 32K tokens to
$1.28\times$ at 128K, because it reduces only routing, not the model's weight
reads or the sparse attention.  Re-anchors still account for about half of
the remaining chunk scoring, and abrupt topic changes make them more
frequent.  The certificate needs frozen chunk representations, a score that
is 1-Lipschitz in the per-head scores, and about 48~MB of metadata and 128~MB
of slack chunks per request at 128K tokens; when the cache is offloaded,
about a quarter of prefetched chunks are never used.

\bibliography{refs}

\newpage
\appendix

\section{Implementation}
\label{app:impl}

\paragraph{State per layer and KV head.}
An anchor stores the anchor queries ($|\mathcal G|\times d$), the group scores
$s_\tau(j)$, the per-head scores $s_{\tau,h}(j)$ ($|\mathcal G|\times N_\tau$),
the norms $\nu_j$, the projections $P^\top\kappa_j$ ($N_\tau\times p$), and the
residual norms $\norm{\kappa_j^\perp}$, together with the envelope's
breakpoints and the indices of the lease and the fresh chunks.  The total is
$N_\tau(|\mathcal G|+p+3)$ numbers plus $|\mathcal G|d$ and the envelope.  For
example, with $N_\tau=2{,}048$ chunks, $|\mathcal G|=4$, and $p=16$, this is
about 188\,KB in 32-bit floats per layer and KV head, against 32\,KB of keys
and values for each 64-token chunk in 16-bit precision with $d=128$.  Over the
32 layers and 8 KV heads of Llama-3.1-8B, these are the 48~MB of metadata per
request in Section~\ref{sec:ablation} and 8~MB per slack chunk, or 128~MB for
$e=16$.  The basis
$P$ is computed once per request from the prefix chunk representations, at a
cost of $O(N_\tau d^2)$ per layer and KV head.

\paragraph{Building the envelope.}
Lines are sorted by slope $\nu_j$ once at the anchor.  A monotone scan keeps
the lines that are maximal for some $r\ge0$ and records their crossing
points.  A lease update removes the chunks that enter the lease and inserts
the chunks that leave it; since the slope order is kept, the envelope is
rebuilt in $O(|\Omega|)$ time without sorting again.

\paragraph{Step kernel.}
For a batch of requests, one kernel launch per layer computes the drift of
each KV head's query group, gathers the leased and fresh chunk
representations, scores them, selects the $k$-th score with a small
selection network, and evaluates the envelope by binary search over its
breakpoints.  It writes one flag per KV head.  The flags are compacted by a
prefix sum, and a second kernel runs the repair only for flagged heads: the
norm screen as a vectorized comparison over the stored scalars, the low-rank
screen on its survivors, exact scoring of the remaining candidates, and the
lease update.  Re-anchoring calls the router's full scoring kernel, which
also rebuilds the stored state.

\paragraph{Prefetching.}
Prefetches are issued on a separate stream into a staging area of fixed size
on the GPU.  A repair first looks for entering chunks in the lease, then in
the staging area, and fetches only the rest synchronously.  Staged chunks
that do not enter at the next repair or re-anchor are evicted first.

\section{Worked Example}
\label{app:example}

This appendix recomputes Figure~\ref{fig:overview}.  There are eight routable
chunks, a route of $k=2$, and slack $e=1$.  The anchor scores and norms are:

\begin{center}
\small
\begin{tabular}{@{}lcccccccc@{}}
\toprule
Chunk & A & B & C & D & E & F & G & H \\
\midrule
$s_\tau(j)$ & 5.0 & 4.6 & 4.1 & 3.2 & 3.0 & 2.4 & 1.8 & 1.0 \\
$\nu_j$ & 2.0 & 1.5 & 1.8 & 2.5 & 1.0 & 4.0 & 1.2 & 2.0 \\
\bottomrule
\end{tabular}
\end{center}

\paragraph{Anchor.}
The lease is $L=\{\mathrm A,\mathrm B,\mathrm C\}$, the route is
$\{\mathrm A,\mathrm B\}$, and $\Omega=\{\mathrm D,\dots,\mathrm H\}$.  On
$r\in[0,0.6]$, the envelope is D's line $3.2+2.5r$ up to $r=0.533$, where F's line
$2.4+4r$ overtakes it; E, G, and H stay below.  Before any step is taken, the
weakest route chunk is bounded below by B's line $4.6-1.5r$, which meets the
envelope at $r=0.35$; this is the dashed disk in panel~(a).
Proposition~\ref{prop:horizon} uses $g_1=4.6-3.2=1.4$ and $\nu_{\max}=4.0$ and
guarantees $r<1.4/8=0.175$, the dotted disk.

\paragraph{Steps 1--5.}
The leased chunks are scored exactly at each step, and B is the second best
throughout:

\begin{center}
\small
\begin{tabular}{@{}lcccccc@{}}
\toprule
Step & 1 & 2 & 3 & 4 & 5 & 6 \\
\midrule
$r_t$ & 0.10 & 0.18 & 0.25 & 0.31 & 0.38 & 0.52 \\
$\theta_t$ & 4.55 & 4.50 & 4.42 & 4.30 & 4.20 & 4.05 \\
$U(r_t)$ & 3.45 & 3.65 & 3.83 & 3.98 & 4.15 & 4.50 \\
Test & pass & pass & pass & pass & pass & fail \\
\bottomrule
\end{tabular}
\end{center}

\noindent
Each $\theta_t$ is at least B's lower bound $4.6-1.5r_t$, as
Lemma~\ref{lem:drift} requires.  Step~5 passes with a margin of $0.05$ at
$r_5=0.38$, outside the dashed disk, because the exact threshold $4.20$ is above
the bound $4.03$.  At step~5, the entry radius of D is
$(4.20-3.2)/2.5=0.40$ and that of F is $(4.20-2.4)/4.0=0.45$; with a lookahead of
$\lambda=0.05$, D is prefetched and F is not.

\paragraph{Repair at step 6.}
The exact scores are A $4.70$, B $4.05$, and C $3.90$, so $\theta_6=4.05$, below
$U(0.52)=4.50$.  The norm screen evaluates $s_\tau(j)+0.52\,\nu_j$: D $4.50$,
E $3.52$, F $4.48$, G $2.42$, and H $2.04$, so $C^{(1)}=\{\mathrm D,\mathrm F\}$.
The low-rank screen gives $u_6(\mathrm D)=4.31$ and $u_6(\mathrm F)=3.71$, since
the drift is nearly orthogonal to F's dominant directions, so
$C^{(2)}=\{\mathrm D\}$.  Rescoring D gives $s_6(\mathrm D)=4.12>\theta_6$, and
the route becomes $\{\mathrm A,\mathrm D\}$.  The new lease is the three best of
$\{\mathrm A,\mathrm B,\mathrm C,\mathrm D\}$, namely A, D, and B, with B as
slack; C rejoins $\Omega$ with its anchor line $4.1+1.8r$.  D was staged at
step~5, so the repair needs no synchronous transfer.  Four chunk scores are
computed at step~6 against eight for a full scoring.

\paragraph{Without slack.}
With $e=0$, C is omitted from the start, and its line $4.1+1.8r$ tops the
envelope.  The test passes at step~2 ($4.42<4.50$) but fails at step~3, where
$U(0.25)=4.55>4.42$, so the lease without slack ends three steps earlier.

\section{Slack and Cost Model}
\label{app:cost}

Let a chunk score cost $\sigma=|\mathcal G|d$ multiply-adds.  Per-step routing
costs $N\sigma$.  A certified step of \method costs $(k+e+|F_t|)\sigma$ for the
candidates, $|\mathcal G|d$ for the drift, and a logarithmic envelope lookup.
If a lease lasts $H_e$ steps and ends with a re-anchor, the amortized
routing cost per step is
\begin{equation}
  \bar c(e)\approx(k+e+\bar f)\,\sigma+\frac{N\sigma}{H_e},
\end{equation}
where $\bar f$ is the average number of fresh chunks.  Under linear drift,
Proposition~\ref{prop:horizon} gives $H_e\ge g_e/(2v\nu_{\max})$, so
\begin{equation}
  \bar c(e)\lesssim(k+e+\bar f)\,\sigma+\frac{2v\nu_{\max}N\sigma}{g_e}.
\end{equation}
The first term grows by $\sigma$ per slack chunk and the second falls as the
gap $g_e$ widens, so slack pays while
$2v\nu_{\max}N(1/g_{e}-1/g_{e+1})>1$, that is, while the next chunk's score
gap is large relative to the drift rate.  Repairs make $H_e$ longer than a
single lease, since a repaired lease continues without re-anchoring, and
their cost, $|\Omega|$ scalar comparisons, $|C^{(1)}_t||\mathcal G|p$
low-rank operations, and $|S_t|\sigma$, is usually far below $N\sigma$.
Because the bound is conservative, the measured lease lengths are a better
guide to $e$ than the bound itself; Table~\ref{tab:slack} shows the measured
trade-off.

\paragraph{Accounting at 128K tokens.}
The measured outcomes in Table~\ref{tab:lifetime} account for the 92 chunks
scored per cell in Table~\ref{tab:main}.  A certified step scores the 48
leased chunks and at most two fresh ones, a repaired step adds 6.7 rescored
chunks, and a re-anchor scores all 2,048.  Ignoring fresh chunks,
\[
0.872\cdot48+0.106\cdot(48+6.7)+0.022\cdot2{,}048\approx92.8,
\]
close to the measured 92, and the re-anchors contribute about 45 of these
chunks.  Lowering the re-anchor rate is therefore the largest remaining
saving: at 2.2\% of steps, re-anchoring costs about as much exact scoring as
all certified and repaired steps together.  The router speedup of
$9.1\times$ is below the $2{,}048/92\approx22$-fold reduction in scored
chunks because the drift, envelope lookups, screens, and lease updates add
work that the full router does not do.

\paragraph{Context length.}
The numbers behind Figure~\ref{fig:context} are:

\begin{center}
\small
\setlength{\tabcolsep}{4pt}
\begin{tabular}{@{}lccccc@{}}
\toprule
Context & Chunks & Full & \method & Speedup & Scored \\
\midrule
32K & 512 & 39.8 & 43.1 & $1.08\times$ & 13.1\% \\
64K & 1024 & 30.1 & 34.9 & $1.16\times$ & 7.4\% \\
128K & 2048 & 20.1 & 25.8 & $1.28\times$ & 4.5\% \\
\bottomrule
\end{tabular}
\end{center}

\noindent
Throughput is in tokens per second, and the last column is the share of
chunks \method scores exactly per cell.

With an offloaded cache, the same trade-off applies to memory: $e$ slack
chunks occupy $e$ chunk slots of GPU memory per layer and KV head, and each
avoided fetch saves a chunk transfer.  The cost model then adds the expected
number of synchronous fetches per step, which the lease reduces to the
repairs whose entering chunks were not staged in time.  Each fetch moves one
chunk of 32~KB, so the full router's 0.42 synchronous fetches per cell, over
256 cells and 10.9 steps per second, account for its
$0.42\cdot256\cdot32\,\text{KB}\cdot10.9\approx37.5$~MB/s of PCIe traffic in
Table~\ref{tab:offload}.

\end{document}